\documentclass[10pt,twocolumn,letterpaper]{article}

\usepackage[pagenumbers]{cvpr}

\usepackage{graphicx}
\usepackage{amsmath}
\usepackage{amssymb}
\usepackage{booktabs}
\usepackage{multirow}
\usepackage{xcolor}
\usepackage{caption}
\usepackage{placeins}

\definecolor{cvprblue}{rgb}{0.21,0.49,0.74}
\usepackage[pagebackref,breaklinks,colorlinks,allcolors=cvprblue]{hyperref}
\hypersetup{pdftitle={Small Vision-Language Models See More Than They Say: Label-Free Self-Teaching from Their Own Attention},
  pdfauthor={Haziq Mohammad Khalid, Omar Arif}}

\title{Small Vision--Language Models See More Than They Say:\\Label-Free Self-Teaching from Their Own Attention}

\author{Haziq Mohammad Khalid \qquad Omar Arif\\
American University of Sharjah, Sharjah, UAE}

\begin{document}
\maketitle

\begin{abstract}
Small vision--language models (VLMs) often attend to the right objects when answering a spatial question, yet still
give the wrong answer. We turn that disconnect into a label-free training signal. From a single frozen forward pass,
we read each named object's location from the model's own attention maps, apply a fixed geometric rule to obtain a
pseudo-label, and train one input-independent vector added at the answer position. No gold labels are used for
training or for model selection. Across four VLM families (0.8B--9B parameters), this single vector gains up to
$+16.8$ points on CV-Bench and EmbSpatial-Bench and retains $58$--$96\%$ of the gold-label gain whenever the attention
oracle outperforms the frozen model. On EmbSpatial-2D, a label-free Qwen3.5-9B matches the frozen Qwen3.5-27B
($88.5$ vs.\ $88.9\%$). Trained without labels on a single benchmark, the vector significantly improves 12 of 16 unseen
spatial benchmarks. Using automatically selected localization heads extends the teacher to 3D distance ($+14.2$ points
on CV-Bench Distance). Across model scale, the gap between what the attention locates and what the model answers
narrows from $+20.7$ points at 2B to $+2.4$ at 27B. At 27B, the attention teacher no longer finds errors the model can
fix from its own attention, and the remaining mistakes are consistent with perception rather than readout failures.
\end{abstract}

\section{Introduction}
\label{sec:intro}

\begin{figure*}[t]
  \centering
  \includegraphics[width=\linewidth]{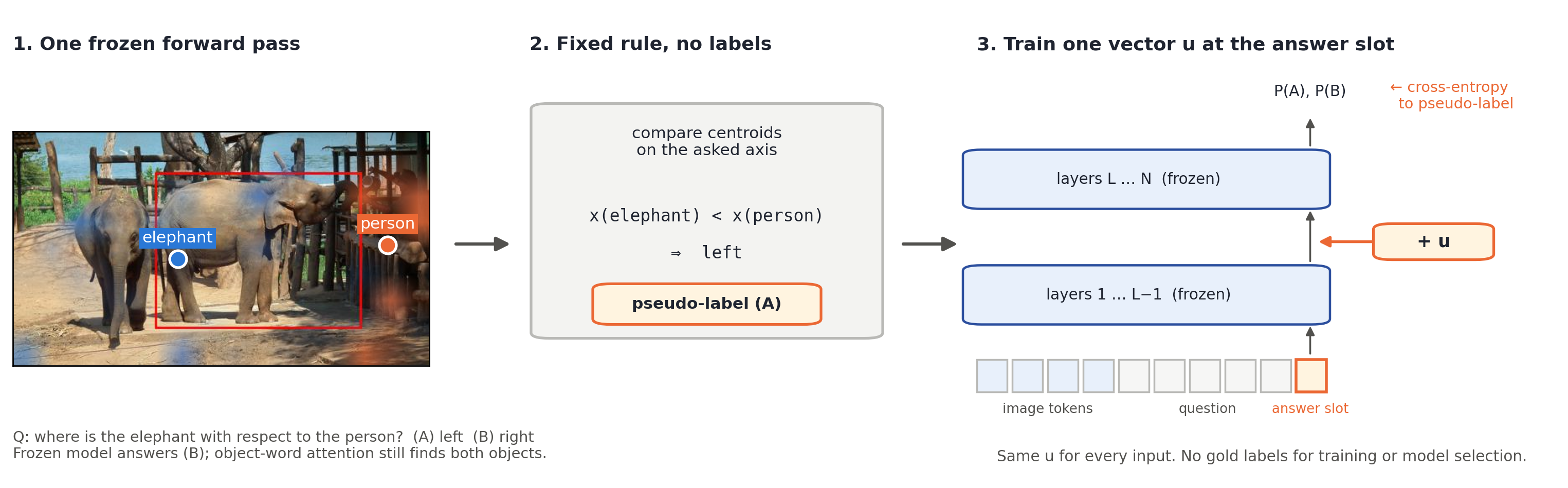}
  \caption{\textbf{Overview of our label-free self-teaching method.} (1) A single frozen forward pass gives each named
  object word's attention over the image, summarized by its centroid. (2) A fixed geometric rule compares the centroids
  along the asked axis to produce a pseudo-label. (3) One learned vector $u$, shared across all inputs, is added to the
  hidden state of the answer slot at layer $L$ and trained with cross-entropy against the pseudo-label while the
  backbone stays frozen. The red bounding box is part of the original CV-Bench image.}
  \label{fig:overview}
\end{figure*}

Small vision--language models are the ones most practitioners can afford to run, yet they remain unreliable on basic
spatial relations. Much of that weakness is not perceptual: even when a model answers wrongly, its attention often
lands on the right image regions~\cite{knowwhere,seeingnot}, and the correct relation can often be decoded directly
from its hidden states~\cite{knowingsaying}. In short, the model sees where the objects are, but fails to read that
information out into an answer. Existing fixes, such as prompt tuning~\cite{lester}, low-rank adapters~\cite{lora}, or
learned steering vectors~\cite{live,mtv,mfv}, all require labelled data.

We ask whether the model's own attention can supply those labels instead. For a question like ``Where is the elephant
with respect to the person?'', one frozen forward pass gives each object word's attention over the image, from which a
2D centroid and a fixed geometric rule produce an answer. On CV-Bench Relation, this simple attention oracle is right
$88.6\%$ of the time on Qwen3.5-2B, whereas the frozen model answers only $77.7\%$ correctly. We use these
attention-derived answers as pseudo-labels to train a single input-independent vector added at the answer position
(Fig.~\ref{fig:overview}). The backbone stays frozen, and no gold labels are used anywhere, including for selecting the
training epoch.

This simple setup recovers most of what supervised training gives. On CV-Bench Relation, the label-free vector lifts
Qwen3.5-2B to $91.8\%$, surpassing its own pseudo-labels, and raises LLaVA-1.5-7B from $64.8\%$ to $81.5\%$. On
EmbSpatial-2D, label-free Qwen models from 2B to 9B finish within one point of gold-label training, and a label-free
Qwen3.5-9B matches the frozen Qwen3.5-27B ($88.5$ vs.\ $88.9\%$, not significantly different). Trained without labels
on CV-Bench Relation alone, the vector also significantly improves 12 of 16 unseen spatial benchmarks spanning depth,
distance, size, multi-hop questions, and rotation.

Self-teaching from attention only works when the model's attention is more accurate than its answers. Measuring this
gap from the same frozen forward pass shows that it closes with scale: on EmbSpatial-2D, it narrows from $+20.7$ points
at 2B to $+2.4$ at 27B, and the label-free gain shrinks alongside it. Probing Qwen3.5-27B on four harder settings shows
the same boundary, where the attention teacher no longer beats the model and remaining errors are consistent with
perception rather than readout failures.

\paragraph{Contributions.}
\begin{itemize}
  \item A label-free way to teach spatial relations to a frozen VLM: one forward pass extracts object locations from
        attention, a fixed rule produces pseudo-labels, and one input-independent vector is trained at the answer
        position with no gold labels.
  \item Gains across four VLM families (0.8B--9B) that retain most of gold-label training, transfer to 12 of 16 unseen
        benchmarks, pass shortcut controls, and extend to 3D distance via localization heads.
  \item An analysis of how the attention-versus-answer gap closes with scale, showing that by 27B remaining failures
        are consistent with perception rather than readout errors.
\end{itemize}

\section{Related Work}

\paragraph{Locating versus answering.}
Recent studies show that VLMs often attend to the right regions or encode the answer internally while still answering
wrongly~\cite{knowwhere,seeingnot,knowingsaying}, with visual evidence encoded just as strongly on failed items as on
correct ones~\cite{nooralahzadeh}. AdaptVis~\cite{adaptvis} rescales attention at inference time, and concurrent
work~\cite{zou} studies which depth cues VLMs rely on. In our prior work~\cite{relhome}, we read object coordinates
from LLaVA-1.5's attention, showed that they answer CV-Bench relation questions better than the model itself, and
trained an answer-position token with gold labels. Here we replace those gold labels with pseudo-labels from the
model's own attention, study how the gap behaves across scale, and extend the teacher to 3D distance.

\paragraph{Prompt tuning and steering, with and without labels.}
Adding one learned vector at an intermediate layer sits close to prompt tuning~\cite{lester}, prefix
tuning~\cite{prefixtuning}, and bias-only representation interventions~\cite{reft}. Other methods inject in-context or
function vectors into VLM activations~\cite{live,mtv,mfv}, or tune steering layers and scales on labelled spatial
data~\cite{gan}. Soft tokens can match LoRA on 10-shot detection with gold boxes~\cite{gare}. For spatial tasks in
particular, Fu et al.~\cite{hips} found that even supervised prompt tuning gave only marginal gains on depth and
correspondence, suggesting that lightweight prompt-style interventions might be too weak for geometric reasoning. Our results challenge that picture: a single learned vector brings substantial gains on 2D relations and 3D distance
(Sec.~\ref{sec:distance}), even without labels.

For CLIP, several methods learn prompts without labels from the model's own predictions or
confidence~\cite{upl,pouf,lafter,tpt,menghini}, alongside self-training~\cite{noisystudent} and unsupervised
elicitation in language models~\cite{ccs,icm}. Here, however, training on the model's own answers yields nothing
($-0.8$ points, Sec.~\ref{sec:why}); supervision must come from internal attention through a geometric rule. Closest to
us is SD-RPN~\cite{sdrpn}, which turns a frozen multimodal model's attention into pseudo-labels to train a
crop-and-zoom region predictor for text and document VQA. Instead of cropping with an external predictor, we train one
input-independent vector that changes how the frozen model reads out answers.

\paragraph{Registers and attention sinks.}
Register tokens give vision transformers slots to store global features~\cite{darcet} and can be added at test time
without training~\cite{jiangreg}, though a test-time register leaves LLaVA-Llama-3-8B's eight-benchmark VLM average
unchanged ($46.2$ vs.\ $46.2$)~\cite{jiangreg}. Registers live in the vision encoder and hold image-dependent content,
whereas our vector is input-independent and adjusts decoder readout at the answer position (adding it directly to the
final prompt token instead of a dedicated answer slot costs only $1.7$ points, Appendix~\ref{app:further}).

Relatedly, VLMs exhibit visual attention sinks, where a few image tokens absorb large attention mass from all text
tokens without carrying local content~\cite{var,luo,neo}. Redistributing sink attention changes VQA accuracy little,
such as $+0.8$ points on CV-Bench 2D for LLaVA-1.5-7B~\cite{var}. Our teacher is largely insensitive to sinks because
it compares two objects' locations, so any shared pull toward a sink cancels: raw centroids stay within about one point
of our cleaned ones on Qwen models, and zeroing sinks does not help the teacher there (Appendix~\ref{app:sinks}).

\paragraph{Attention as localization.}
Kang et al.~\cite{kang} showed that a few attention heads in large VLMs localize objects accurately and can be chosen
without labels via attention mass and spatial entropy. We adapt this criterion into a dataset-level vote to extract
bounding boxes for 3D distance, then pair them with a ground-plane model~\cite{hoiem}.

\section{Method}

\subsection{The slot token}
We duplicate the final prompt token and treat the copy as an \emph{answer slot} whose logits give the prediction,
giving the intervention its own position rather than perturbing the last real prompt token. At decoder layer $L$, we
add one learned vector $u \in \mathbb{R}^H$, identical for every input, to the answer slot's hidden state $h$:
\begin{equation}
  h \leftarrow h + \min\!\left(1,\ \frac{\lVert h\rVert}{\lVert u\rVert}\right) u .
\end{equation}
The norm cap prevents $u$ from exceeding the magnitude of the state it is added to. For every model, $L$ sits at $0.44$
of the decoder depth. During training, we parameterize $u$ through a small MLP of a learned seed vector, carried over
from our prior setup; optimizing $u$ directly ($2{,}048$ parameters for Qwen3.5-2B) gives the same accuracy ($93.4$
vs.\ $94.0\%$, $p=0.19$ with gold labels; Table~\ref{tab:cost}). After training, the MLP is discarded and only the
single vector $u$ is deployed.

\subsection{Pseudo-labels from attention}
\label{sec:oracle}
We run one frozen forward pass on each image and question and take the attention from each named object word's tokens
to the image tokens at one softmax-attention layer, averaged across heads. Because hybrid models like Qwen3.5
interleave linear-attention and softmax-attention layers, we always pick the softmax-attention layer nearest $0.44$ of
the decoder depth, fixed without labels. To remove shared background attention, we subtract the mean image attention
of all text tokens after the image, zero values below the map's $0.75$ quantile, and take the centroid $(x,y)$ of what
remains. This post-processing, the depth, and the training hyperparameters below are carried over unchanged from our
prior work~\cite{relhome} and were never tuned for any label-free run, model, or benchmark (Appendix~\ref{app:impl}).
Object words come from each benchmark's question template or option text (CV-Bench object names, EmbSpatial option
sentences) and are matched in the prompt by string match.

A fixed geometric rule turns these centroids into a pseudo-label, falling back to the frozen model's answer if an
object word is not found or the rule is undecided. We call the rule's accuracy the \emph{oracle} accuracy:
\begin{itemize}
  \item \textbf{CV-Bench Relation} (two options naming an axis): compare the two centroids along the asked axis.
  \item \textbf{EmbSpatial-2D} (four sentence options with distractors): score each option by the signed centroid
        offset in its named direction and pick the largest positive score, without telling the rule the correct axis.
\end{itemize}

\subsection{Localization heads for 3D distance}
\label{sec:lochead}
Head-averaged attention is accurate enough for 2D centroids, but too diffuse to capture an object's extent or bottom
edge, which 3D distance requires (Fig.~\ref{fig:lochead}b). From the same frozen forward pass, we instead save per-head
maps and select localization heads without labels following Kang et al.~\cite{kang}, who identify localizing heads by
high image-attention mass and low spatial entropy (attention focused on a single compact region). We adapt this
criterion into a dataset-level vote: for each named object, among heads in the top $30\%$ by image-attention mass, the
three with the lowest spatial entropy receive a vote, and we keep the three most-voted heads overall. Averaging their
normalized maps and taking the bounding box of the largest connected region above half the peak yields one tight box
per object (Fig.~\ref{fig:lochead}c).

To answer ``Which of $A$ and $B$ is closer to $C$?'', we project each box's bottom-centre $(x, y_b)$ onto a flat ground
plane~\cite{hoiem}, assuming a level camera with the horizon at mid-image ($y_h$) and a $60^\circ$ horizontal field of
view (fixing focal length $f$ relative to image width $W$):
\begin{equation}
  X = \frac{x - W/2}{y_b - y_h}, \qquad Z = \frac{f}{y_b - y_h},
\end{equation}
where $Z$ is depth from the camera and $X$ is lateral offset (camera height scales both uniformly and cancels in
distance comparisons). We pick whichever of $A$ or $B$ is closer to $C$ on the $(X, Z)$ plane, falling back to 2D
centre distance if any box bottom sits at or above the horizon ($y_b \le y_h$). All constants were fixed in advance.

\subsection{Training and selection without labels}
We train the vector with cross-entropy on the answer letter at the answer slot, summing probability over its token
forms (\texttt{"A"}, \texttt{" A"}, \texttt{"(A"}), using AdamW (learning rate $3\times 10^{-4}$, weight decay
$10^{-4}$) for four epochs. The frozen prefix is encoded once and cached so gradients flow only through the answer slot
above layer $L$. We pick the best epoch by validation accuracy against \emph{pseudo-labels} on held-out items.

\begin{table*}[t]
\centering
\small
\setlength{\tabcolsep}{4.5pt}
\begin{tabular}{llccccccc}
\toprule
Model & Benchmark & Frozen & Oracle & Label-free & Gain [95\% CI] & Gold-label & Label-free $-$ gold & Kept \\
\midrule
Qwen3.5-2B   & CV-Bench Rel.  & 77.7 & 88.6 & \textbf{91.8} & $+14.2$ [$+10.6$, $+17.7$] & 94.0 & $-2.2$ [$-3.8$, $-0.5$] & 87\% \\
Qwen3-VL-2B  & CV-Bench Rel.  & 88.3 & 89.8 & \textbf{90.9} & $+2.6$ [$+0.3$, $+5.1$]    & 92.8 & $-1.8$ [$-3.7$, $+0.2$] & 58\% \\
LLaVA-1.5-7B & CV-Bench Rel.  & 64.8 & 84.5 & \textbf{81.5} & $+16.8$ [$+12.8$, $+20.9$] & 84.0 & $-2.5$ [$-4.6$, $-0.3$] & 87\% \\
Qwen3.5-0.8B & CV-Bench Rel.  & 70.8 & 87.7 & \textbf{80.0} & $+9.2$ [$+5.7$, $+12.8$]    & 86.5 & $-6.5$ [$-9.4$, $-3.5$] & 59\% \\
Gemma 4 E4B  & CV-Bench Rel.  & 82.5 & 77.7 & 84.5          & $+2.0$ [$-1.4$, $+5.5$]    & 89.5 & $-5.1$ [$-8.0$, $-2.2$] & 29\% \\
\midrule
Qwen3.5-0.8B & EmbSpatial-2D  & 52.6 & 89.9 & \textbf{68.0} & $+15.4$ [$+13.3$, $+17.5$] & 72.7 & $-4.6$ [$-6.1$, $-3.1$] & 77\% \\
Qwen3.5-2B   & EmbSpatial-2D  & 71.2 & 91.9 & \textbf{81.8} & $+10.6$ [$+8.8$, $+12.3$]  & 82.2 & $-0.5$ [$-1.5$, $+0.6$] & 96\% \\
Qwen3-VL-2B  & EmbSpatial-2D  & 69.6 & 92.5 & \textbf{85.3} & $+15.7$ [$+13.8$, $+17.5$] & 86.1 & $-0.9$ [$-2.0$, $+0.2$] & 95\% \\
Qwen3.5-4B   & EmbSpatial-2D  & 81.0 & 92.2 & \textbf{87.3} & $+6.4$ [$+5.0$, $+7.7$]    & --   & --                      & -- \\
Qwen3-VL-8B  & EmbSpatial-2D  & 84.0 & 91.8 & \textbf{87.9} & $+3.9$ [$+2.8$, $+5.0$]    & 88.6 & $-0.7$ [$-1.8$, $+0.4$] & 85\% \\
Qwen3.5-9B   & EmbSpatial-2D  & 79.9 & 92.4 & \textbf{88.5} & $+8.5$ [$+7.0$, $+10.0$]    & 89.4 & $-0.9$ [$-1.8$, $-0.1$] & 89\% \\
Gemma 4 E4B  & EmbSpatial-2D  & 67.7 & 81.6 & \textbf{77.3} & $+9.6$ [$+7.8$, $+11.3$] & 79.3 & $-2.0$ [$-3.3$, $-0.6$] & 83\% \\
\bottomrule
\end{tabular}
\caption{\textbf{Label-free vs.\ gold-label slot token} (accuracy in \%, letter likelihood, 5-fold CV). \emph{Oracle}
is the accuracy of the attention pseudo-labels (undecided items fall back to the frozen answer). \emph{Kept} is the
share of the gold-label gain recovered without labels.}
\label{tab:main}
\end{table*}

\subsection{Measuring the gap}
\label{sec:gap}
Self-teaching can only help when the attention oracle is right where the frozen model is wrong. We define this gap as
$\text{gap} = \text{oracle accuracy} - \text{frozen accuracy}$, computed from the same frozen forward pass on the same
items. Training itself uses no labels, while evaluating the gap on a small labelled sample gives a fast one-pass check
of how much a model can benefit (Appendix~\ref{app:gap}).

\section{Experiments \& Results}

\paragraph{Setup.}
We evaluate on CV-Bench~\cite{cvbench} Relation ($650$ items) and Distance ($600$ items), and
EmbSpatial-Bench~\cite{embspatial} 2D ($2{,}434$ items) and depth ($1{,}206$ items), across nine models from four
families: Qwen3.5 (0.8B, 2B, 4B, 9B, 27B)~\cite{qwen35}, Qwen3-VL (2B, 8B)~\cite{qwen3vl}, LLaVA-1.5-7B~\cite{llava15},
and Gemma~4 E4B~\cite{gemma4}. All main runs use five-fold cross-validation over the full benchmark, so every item is
scored by a vector that never trained on it; each fold's non-test split provides $65$ validation items and up to $455$
training items. Throughout, we score by \emph{letter likelihood} (the option letter with highest log-probability at the
answer position) so that formatting quirks or truncated generations do not distort results, and report paired bootstrap
$95\%$ confidence intervals and McNemar tests.

\subsection{Label-free gains on small VLMs}
\label{sec:main}

\begin{figure*}[t]
  \centering
  \includegraphics[width=0.82\linewidth]{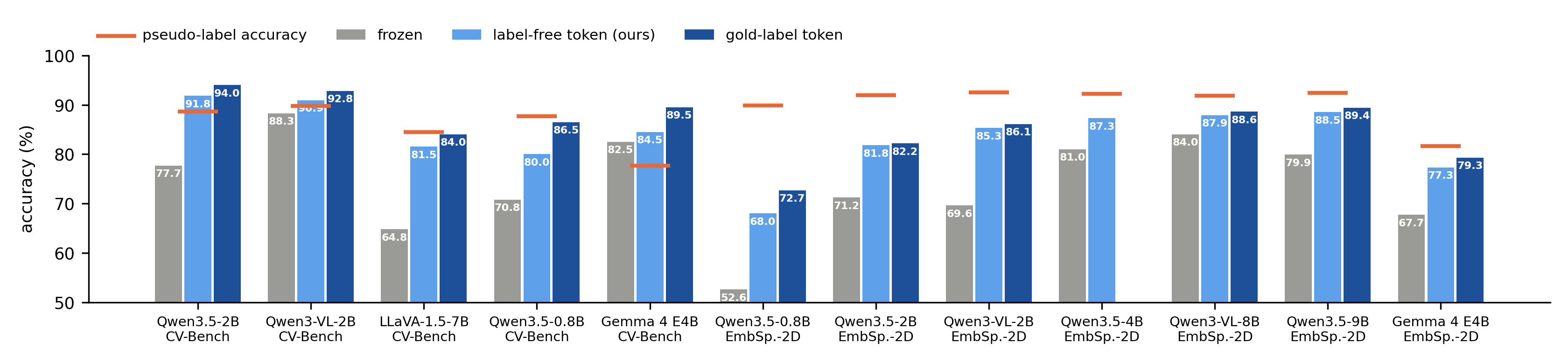}
  \caption{\textbf{Frozen models vs.\ label-free and gold-label slot tokens} (letter likelihood). Orange bars show
  oracle accuracy (the pseudo-labels used to train the label-free token). No gold-label token was trained for
  Qwen3.5-4B.}
  \label{fig:results}
\end{figure*}

Table~\ref{tab:main} and Fig.~\ref{fig:results} summarize the main results across all four model families. Whenever the
attention oracle outperforms the frozen model, the label-free vector yields reliable gains and recovers $58$--$96\%$ of
what gold-label training achieves. The gap between label-free and gold-label training is especially narrow on
EmbSpatial-2D, where Qwen models from 2B to 9B all land within a single point of supervised training (statistically
significant only at 9B, $p=0.04$), and Gemma~4 E4B lands within two points. On CV-Bench Relation, the 2B models and
LLaVA-1.5-7B likewise stay within about two points of gold-label training, with a wider margin only on the smallest
0.8B model.

\begin{table*}[t]
\centering
\footnotesize
\setlength{\tabcolsep}{4pt}
\begin{tabular}{llccccccc}
\toprule
 & Benchmark & $n$ & Folds & Frozen & Token & Token $-$ frozen & LoRA, gold & LoRA, label-free \\
\midrule
\multirow{8}{*}{\rotatebox{90}{near}}
& EmbSpatial-2D                    & 1000 & 1 & 70.3 & 76.2 & $+5.9$ [$+4.0$, $+7.9$]$^\ast$   & 84.5 & 83.1 \\
& VSR (2D subset)                  & 395  & 1 & 77.7 & 79.5 & $+1.8$ [$-3.8$, $+7.3$]          & 78.5 & 73.4 \\
& SpatialMQA                       & 1000 & 5 & 57.5 & 63.5 & $+6.0$ [$+3.8$, $+8.2$]$^\ast$   & 67.1 & 65.7 \\
& EmbSpatial-2D, rotated $180^\circ$ & 1000 & 5 & 53.1 & 56.8 & $+3.7$ [$+1.8$, $+5.6$]$^\ast$ & 63.5 & 64.2 \\
& What'sUp COCO, two objects       & 440  & 1 & 63.0 & 85.0 & $+22.0$ [$+18.2$, $+26.1$]$^\ast$ & 98.2 & 94.5 \\
& What'sUp GQA, two objects        & 264  & 1 & 64.0 & 89.4 & $+25.4$ [$+20.1$, $+30.3$]$^\ast$ & 98.9 & 98.1 \\
& SPHERE position                  & 185  & 1 & 77.8 & 85.4 & $+7.6$ [$+2.7$, $+12.4$]$^\ast$  & 91.4 & 89.2 \\
& ViewSpatial camera direction     & 894  & 1 & 56.5 & 63.3 & $+6.8$ [$+4.3$, $+9.4$]$^\ast$   & 80.1 & 70.8 \\
\midrule
\multirow{8}{*}{\rotatebox{90}{far}}
& CV-Bench Depth                   & 600  & 5 & 88.5 & 91.8 & $+3.3$ [$+1.3$, $+5.4$]$^\ast$   & 86.1 & 89.6 \\
& EmbSpatial depth                 & 1000 & 5 & 56.4 & 61.8 & $+5.4$ [$+2.8$, $+7.9$]$^\ast$   & 62.8 & 63.7 \\
& CV-Bench Distance                & 600  & 5 & 64.7 & 76.9 & $+12.2$ [$+8.7$, $+15.7$]$^\ast$ & 81.9 & 77.5 \\
& SPHERE distance                  & 202  & 5 & 66.3 & 69.4 & $+3.1$ [$-3.0$, $+9.8$]          & 71.5 & 72.1 \\
& SPHERE size                      & 198  & 5 & 71.7 & 79.7 & $+8.0$ [$+2.9$, $+13.5$]$^\ast$  & 81.3 & 78.8 \\
& 3DSRBench$^\ddagger$             & 2625 & 5 & 52.9 & 53.4 & $+0.5$ [$-1.9$, $+3.0$]          & 52.3 & 51.8 \\
& MultihopSpatial, 1 hop           & 750  & 5 & 52.7 & 59.4 & $+6.7$ [$+4.2$, $+9.3$]$^\ast$   & 62.6 & 64.2 \\
& VSR (all relations)              & 1000 & 1 & 73.4 & 75.5 & $+2.1$ [$-0.9$, $+5.1$]          & 77.7 & 76.4 \\
\midrule
& \multicolumn{5}{l}{Mean gain over frozen: near (8) / far (8) / all (16)} & $+9.9$ / $+5.2$ / $+7.5$ & $+17.8$ / $+6.2$ / $+12.0$ & $+14.9$ / $+5.9$ / $+10.4$ \\
\bottomrule
\end{tabular}
\caption{\textbf{Zero-shot transfer from CV-Bench Relation to 16 unseen spatial benchmarks} (Qwen3.5-2B, letter
likelihood). Every method is trained only on CV-Bench Relation; the token is label-free and cross-fitted (see text).
\emph{Near}: 2D left/right/above/below relations between two named objects as in training; \emph{far}: other spatial
question types. Folds: 5 = per-item accuracy averaged over five folds, 1 = fold 0. Brackets: bootstrap $95\%$ CIs;
$^\ast$sign-flip $p<0.05$. $^\ddagger$All 12 subtypes ($2{,}625$ items); by subset: location $+3.7$, height and next-to
$-6.1$ [$-11.9$, $-0.3$], orientation $+1.1$ (Appendix~\ref{app:3dsr}).}
\label{tab:transfer}
\end{table*}

The only setting in Table~\ref{tab:main} where the gain is not statistically significant is Gemma~4 E4B on CV-Bench
Relation ($+2.0$ [$-1.4$, $+5.5$]), where the oracle sits below the frozen model ($77.7$ vs.\ $82.5\%$). Where the gap
is positive, small label-free models catch up to much larger frozen backbones: on EmbSpatial-2D, both label-free
Qwen3.5-9B ($88.5\%$) and label-free Qwen3-VL-8B ($87.9\%$) are statistically indistinguishable from the frozen
Qwen3.5-27B ($88.9\%$, $p=0.55$ and $p=0.14$).

Comparing the trained vector against its own teacher also shows two distinct patterns. On CV-Bench Relation, both Qwen
2B students actually \emph{beat} the noisy pseudo-labels they were trained on: because a single input-independent
vector cannot memorize per-item teacher mistakes, it learns a cleaner readout than the rule itself. On EmbSpatial-2D,
the oracle stays above $91\%$ while both label-free and gold-label tokens plateau together, indicating that the
capacity of a single vector, rather than pseudo-label noise, is the limit there.

\subsection{Transfer to unseen benchmarks}
\label{sec:transfer}

To test whether the vector simply fits one dataset's phrasing or option format, we take a label-free Qwen3.5-2B token
trained solely on CV-Bench Relation and evaluate it zero-shot across 16 unseen spatial benchmarks
(Table~\ref{tab:transfer}). These cover new image domains (indoor scans, COCO, Visual Genome, and $180^\circ$-rotated
images), new formats (captions, yes/no, and two to six options), and new spatial tasks (depth, distance, size, 3D
location, and multi-hop reasoning). Here we use a cross-fitted label-free token: each half of the training pool is
relabelled by a token trained on the other half, and a fresh token is trained on those labels while keeping the
original attention pseudo-labels for validation. Cross-fitting trades $2.0$ points in-domain ($89.8$ vs.\ $91.8\%$) for
stronger transfer.

Overall, the token generalizes broadly: it significantly improves $12$ of the $16$ unseen benchmarks and hurts none,
averaging $+7.5$ points across all 16 ($+9.9$ on near 2D-relation tasks and $+5.2$ on far tasks). On 3DSRBench the net
change is near zero because gains on 3D location questions offset drops on height and next-to items, which are built so
that 2D cues mislead and where both LoRA baselines also drop (Appendix~\ref{app:3dsr}). Rather than memorizing surface
format, the vector improves how the model reads out spatial evidence wherever that evidence applies.

\begin{table*}[t]
\centering
\footnotesize
\setlength{\tabcolsep}{4pt}
\begin{tabular}{lcccccc}
\toprule
Method & Labels & Parameters & Stored & Train time & In-domain & Transfer \\
\midrule
Label-free token                 & 0   & 2{,}048$^\dagger$ & one vector, 8\,KB      & 15.3 min & 91.8 (cross-fitted 89.8) & $+7.5$ \\
Gold-label token                 & 455 & 2{,}048$^\dagger$ & one vector, 8\,KB      & 16.1 min & 94.0 & -- \\
LoRA r=8, gold labels            & 455 & 1.6M              & 6.4\,MB or merged      & 41.5 min & 95.2 & $+12.0$ \\
LoRA r=8, label-free             & 0   & 1.6M              & 6.4\,MB or merged      & 43.8 min & 90.6 & $+10.4$ \\
\bottomrule
\end{tabular}
\caption{\textbf{Training and storage cost} (Qwen3.5-2B, CV-Bench Relation, $455$ training and $65$ validation items,
four epochs on two T4 GPUs, per fold). In-domain: 5-fold letter likelihood. Transfer: mean gain over frozen across the
16 unseen benchmarks of Table~\ref{tab:transfer}. $^\dagger$Deployed vector size; training uses a 4.7M-parameter MLP
over a 256-d seed that is discarded afterward, and optimizing the $2{,}048$ entries directly gives the same accuracy
($-0.6$, $p=0.19$).}
\label{tab:cost}
\end{table*}

Table~\ref{tab:transfer} also includes rank-8 LoRA trained on the exact same splits. Updating $1.6\text{M}$ weights
($6.4$\,MB) and training about $2.7\times$ longer than our single $8$\,KB vector gives LoRA a clear advantage on near
tasks ($+17.8$ for gold-label LoRA vs.\ $+9.9$ for the token). On far tasks the averages are much closer ($+5.2$ vs.\
$+6.2$ for gold-label LoRA and $+5.9$ for label-free LoRA), with a mixed per-benchmark picture: the token leads on
CV-Bench Depth ($+5.7$), is level on 3DSRBench ($+1.1$ [$-0.1$, $+2.4$]), and trails on Distance, MultihopSpatial, and
VSR. We therefore claim broad label-free transfer at a fraction of LoRA's cost, not transfer parity with LoRA.

\subsection{Cost}
\label{sec:cost}

Table~\ref{tab:cost} compares the training and storage footprint of the slot token against rank-8 LoRA. Because the
image and question prefix are encoded once and gradients run only above layer $L$, the token trains roughly $2.7\times$
faster than LoRA while leaving the backbone weights untouched and storing only a single $8$\,KB vector (direct
optimization of the $2{,}048$ entries matches the training MLP). LoRA has zero inference overhead once merged, whereas
the token adds one prompt token per query.

The bigger practical payoff is hardware cost: adding a label-free token lets Qwen3.5-9B match the frozen Qwen3.5-27B on
EmbSpatial-2D ($88.5$ vs.\ $88.9\%$, $p=0.55$) using three times fewer parameters and two 16\,GB T4 GPUs instead of an
80\,GB H100, after about 72 minutes of label-free training per fold.

\subsection{Where the gain comes from}
\label{sec:why}

\begin{table}[b]
\centering
\small
\setlength{\tabcolsep}{4pt}
\begin{tabular}{lccc}
\toprule
 & Blank & Mismatched & Real image \\
\midrule
Frozen            & 51.5 & 51.7 & 77.7 \\
Label-free token  & 60.8 & 60.9 & 91.8 \\
Gold-label token  & 58.9 & 58.8 & 94.0 \\
\bottomrule
\end{tabular}
\caption{\textbf{Image controls} (Qwen3.5-2B, CV-Bench Relation, $650$ items). Majority-answer rate is about $54\%$.}
\label{tab:image}
\end{table}

We run a set of controls on Qwen3.5-2B (CV-Bench Relation) to verify what drives these improvements.

First, the gain genuinely depends on the image. Under blank or mismatched images, the label-free token collapses to
near the $54\%$ majority rate (Table~\ref{tab:image}), showing that it changes how visual evidence is read rather than
storing memorized answers. It also corrects its own teacher, answering $59.5\%$ correctly on the $74$ CV-Bench items
where the pseudo-label is wrong (and $96.0\%$ on the rest).

Second, why train a vector instead of answering with the geometric rule directly? Because the rule is a labelling tool,
not a general inference method: it requires parsing object names, a multiple-choice format with named axes, a
hand-written rule per format, and intermediate attention maps, abstaining whenever any piece is missing. Once trained,
the single vector requires none of that at inference, which is why it transfers to tasks with no rule
(Sec.~\ref{sec:transfer}) and beats the rule in-domain ($91.8$ vs.\ $88.6\%$).

Third, the supervision has to come from the attention pseudo-labels themselves, not from tuning an answer vector in
general. Under the same five-fold protocol, training on the frozen model's own answers yields $-0.8$ [$-2.6$, $+1.1$],
random labels yield $-5.5$ [$-9.8$, $-1.1$], and distilling from a text description of the attention coordinates yields
$-3.1$ [$-4.9$, $-1.4$], compared to $+14.2$ [$+10.6$, $+17.7$] for our attention pseudo-labels.

Finally, simple prompting does not close this gap, while hidden-state probes confirm why a single readout vector can.
Eight in-context demonstrations reach $81.5\%$ on CV-Bench (vs.\ $94.0\%$ for the gold-label token) and add nothing on
EmbSpatial-2D. Rank-8 LoRA on the same data is $1$--$8$ points higher in-domain (at the cost in Sec.~\ref{sec:cost}),
with the token keeping $54$--$93\%$ of LoRA's gain (Table~\ref{tab:gold}). In frozen Qwen3.5-2B, a linear probe at the
answer position already decodes the relation at layer 16 with $88\%$ accuracy even though the model answers only
$77.7\%$ correctly (and sits at chance with a blank image): the relation is already represented internally, and the
token helps bring it out.

\subsection{Scaling behavior and limits at 27B}
\label{sec:scale}\label{sec:27b}

\begin{figure}[t]
  \centering
  \includegraphics[width=\linewidth]{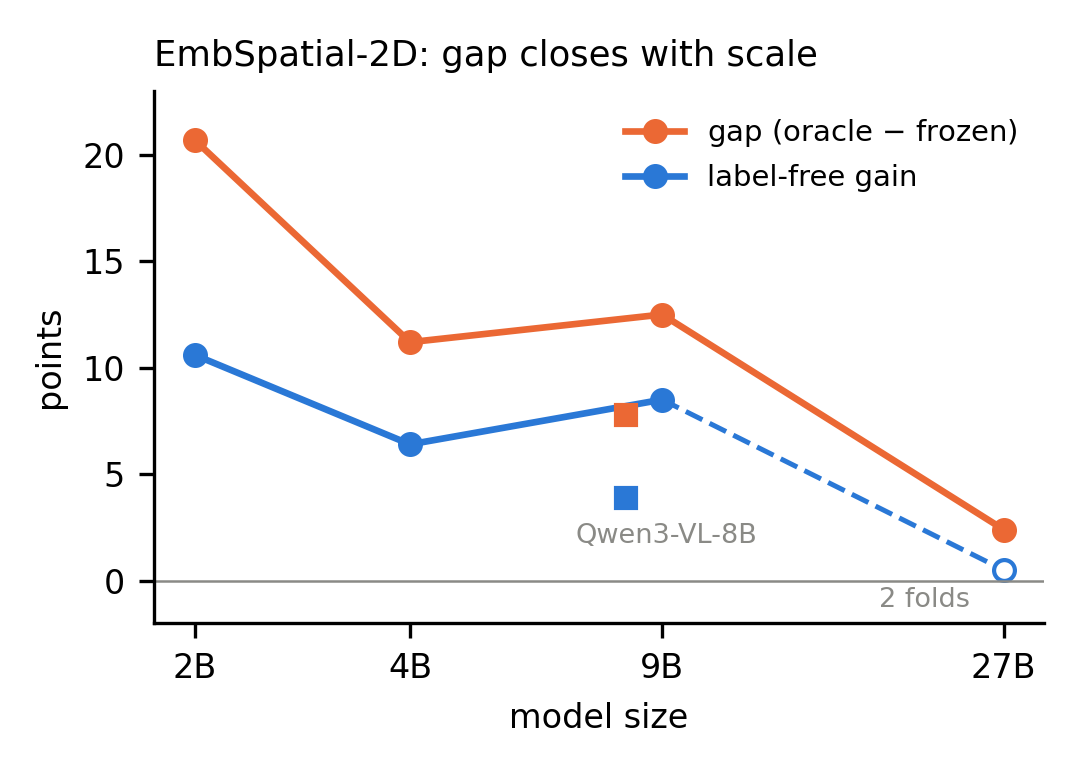}
  \caption{\textbf{Gap (oracle $-$ frozen) and label-free gain by model size on EmbSpatial-2D.} Circles: Qwen3.5;
  squares: Qwen3-VL-8B. The 27B gain is the mean of two folds.}
  \label{fig:scale}
\end{figure}

As models scale up, the gap that our method exploits narrows and eventually closes (Table~\ref{tab:scale},
Fig.~\ref{fig:scale}). Across EmbSpatial-2D from 2B to 27B, the oracle stays flat near $92\%$, meaning small models
already localize the named objects nearly as well as a 27B model. What changes with scale is the frozen model's own
accuracy, which steadily catches up to the oracle. A natural hypothesis is that larger, denser models have enough
capacity to internalize and read out the spatial relations their attention already captures, leaving much less of a
readout bottleneck to fix. While the drop is not strictly monotone (Qwen3.5-9B shows a slightly wider gap and
correspondingly larger gain than 4B), across all 16 trained settings larger gaps consistently yield larger gains, and
zero or negative gaps never produce a reliable gain (Appendix~\ref{app:gap}). The same pattern appears even earlier on
CV-Bench Relation, where models from 4B upward already match or exceed their oracle (e.g., frozen Qwen3.5-9B scores
$95.4\%$ against a $92.0\%$ oracle).

\begin{table}[b]
\centering
\small
\setlength{\tabcolsep}{4pt}
\begin{tabular}{lcccc}
\toprule
Model & Frozen & Oracle & Gap & Label-free gain \\
\midrule
Qwen3.5-2B  & 71.2 & 91.9 & $+20.7$ & $+10.6$ \\
Qwen3.5-4B  & 81.0 & 92.2 & $+11.2$ & $+6.4$ \\
Qwen3-VL-8B & 84.0 & 91.8 & $+7.8$  & $+3.9$ \\
Qwen3.5-9B  & 79.9 & 92.4 & $+12.5$ & $+8.5$ \\
Qwen3.5-27B & 88.9 & 91.3 & $+2.4$  & $+0.5^\ast$ \\
\bottomrule
\end{tabular}
\caption{\textbf{Gap and label-free gain by model size} (EmbSpatial-2D, $2{,}434$ items, letter likelihood).
$^\ast$Two of five folds.}
\label{tab:scale}
\end{table}

\begin{table}[t]
\centering
\small
\setlength{\tabcolsep}{3pt}
\begin{tabular}{lcccc}
\toprule
Benchmark & $n$ & Frozen & Oracle & Gap \\
\midrule
EmbSpatial-2D                      & 2{,}434 & 88.9 & 91.3 & $+2.4$ \\
EmbSpatial-2D, rotated $180^\circ$ & 1{,}287 & 75.8 & 74.6 & $-1.2$ \\
SpatialMQA, camera view            & 1{,}774 & 79.7 & 58.5 & $-21.3$ \\
3DSRBench, location subtypes       & 875     & 78.2 & 56.0 & $-22.2$ \\
MultihopSpatial, 2 hops            & 750     & 69.6 & 59.9 & $-9.7$ \\
\bottomrule
\end{tabular}
\caption{\textbf{Probing Qwen3.5-27B on harder spatial benchmarks} (letter likelihood). Oracle rules were fixed before
each probe. 3DSRBench and MultihopSpatial use localization-head boxes.}
\label{tab:27b}
\end{table}

\begin{figure*}[t]
  \centering
  \includegraphics[width=\linewidth]{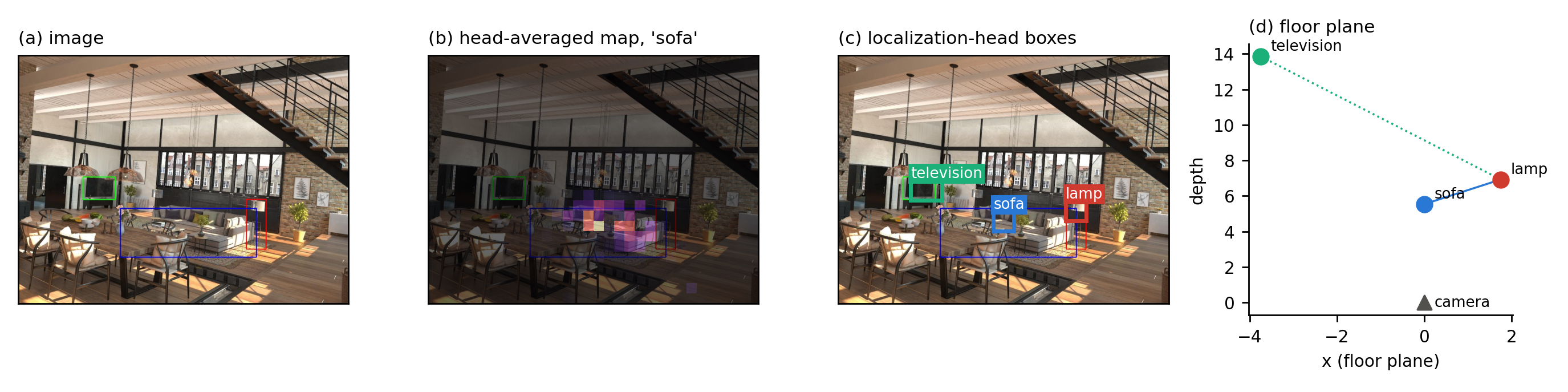}
  \caption{\textbf{Localization heads on a CV-Bench Distance question} (Qwen3.5-2B): ``Which object is closer to the
  lamp, the sofa or the television?'' Coloured outlines in (a) are CV-Bench's own boxes. (b) Head-averaged attention
  for ``sofa'' spreads across the room. (c) Three label-free localization heads yield a tight box per object.
  (d) Projecting box bottoms onto a ground plane places the sofa closer to the lamp. The frozen model answers
  ``television'', while the ground-plane rule correctly answers ``sofa''.}
  \label{fig:lochead}
\end{figure*}

Pushing Qwen3.5-27B onto four harder spatial benchmarks does not reopen this gap (Table~\ref{tab:27b}). Across rotated
EmbSpatial-2D, camera-view SpatialMQA, 3DSRBench location subtypes, and 2-hop MultihopSpatial, the oracle is
consistently below the frozen model: harder images and multi-step spatial queries degrade the attention teacher at
least as much as the model itself (for example, rotating EmbSpatial-2D by $180^\circ$ drops frozen accuracy by $16$
points and oracle accuracy by $17$, and on MultihopSpatial the attention box centre lands inside the true box $64\%$ of
the time (another option's box: $7\%$), yet achieves $\text{IoU}\ge 0.5$ on only $10\%$). Training tokens on fold 0 of
MultihopSpatial and rotated EmbSpatial-2D confirms the diagnosis, yielding $0.0$ points ($8$ of $148$ answers changed)
and $+2.3$ [$-0.8$, $+5.4$], respectively. At 27B scale, the attention teacher no longer finds errors the model can fix
from its own attention, and the remaining mistakes are consistent with perception rather than readout failures (a
hidden-state probe at 27B would test this directly).

\subsection{Extending to 3D distance}
\label{sec:distance}

On small models, the label-free teacher extends past 2D relations to 3D distance using the localization-head pipeline
of Sec.~\ref{sec:lochead} (Fig.~\ref{fig:lochead}). Head-averaged attention orders two objects' bottom edges like the
benchmark's true boxes on only $42$--$52\%$ of pairs, near chance. Switching to the three voted localization heads
(layer 11 head 4, layer 15 head 5, and layer 11 head 0 in Qwen3.5-2B) raises pairwise bottom-edge ordering to
$73$--$76\%$. Plugged into the ground-plane rule on CV-Bench Distance, these boxes yield pseudo-labels at $71.7\%$
accuracy (range $66$--$74\%$ across head counts and thresholds), well above the frozen model's $64.7\%$ (exact
ground-truth boxes would reach $87.3\%$).

Training a single slot vector on these pseudo-labels lifts CV-Bench Distance accuracy from $64.7\%$ to $78.8\%$ ($+14.2$
[$+9.5$, $+18.8$]), once again surpassing its own teacher ($71.7\%$). With gold labels, the same vector reaches
$88.3\%$ ($+23.7$), so the label-free token retains $60\%$ of the gold-label gain ($-9.5$ [$-13.0$, $-6.0$]). In
contrast to Fu et al.~\cite{hips}, who found supervised prompt tuning largely ineffective on depth tasks for other
models, a single vector brings substantial gains on CV-Bench Distance both with and without labels.

\subsection{Other boundaries}
\label{sec:limits}

\paragraph{Multi-round iteration.}
Relabelling the training pool with the student's predictions for additional rounds does not help: two extra rounds
yield $+0.5$ [$-0.8$, $+1.8$] on Qwen3.5-2B CV-Bench, $+0.2$ [$-1.5$, $+1.8$] on Qwen3-VL-2B CV-Bench, and $-0.7$ on
EmbSpatial-2D. Because validation also switches to the previous student's answers, epoch selection rewards copying it,
so the method is best run as a single round.

\paragraph{Four-way depth ranking.}
On EmbSpatial depth (closest or farthest of four objects), exact boxes reach $66.4\%$ versus $55.2\%$ frozen, but
localization-head boxes drop to $51.5\%$: finding the extreme of four objects compounds pairwise errors and needs
cleaner box bottoms than $73$--$76\%$ pairwise accuracy.

\section{Limitations}
Our attention teacher requires questions that explicitly name the objects and geometric rules that map locations to
answers, placing open-ended spatial questions out of scope. Because the method exploits readout gaps, gains concentrate
in smaller models (up to about 9B parameters). Due to compute limits, the 27B training runs cover one or two folds and
seven transfer benchmarks use fold 0. Finally, when labelled data and larger budgets are available, rank-8 LoRA remains
stronger in-domain and transfers further on the trained 2D relation task.

\section{Conclusion}
Small VLMs often see more than they say. Reading where a frozen model attends in one forward pass, turning those
locations into pseudo-labels with a fixed geometric rule, and training one input-independent vector recovers most of
what gold-label training achieves without using a single human label for training or model selection. A quick probe
over a small labelled sample measures the gap that makes this work. As models scale up, that gap closes; by 27B, the
attention teacher no longer finds errors the model can fix, and the remaining mistakes are consistent with perception
rather than readout failures.

{
    \small
    \bibliographystyle{ieeenat_fullname}
    \bibliography{main}
}

\clearpage
\appendix
\setcounter{table}{0}
\renewcommand{\thetable}{A\arabic{table}}

\section{Is the gain a letter-bias correction?}
\label{app:gold}
One natural question is whether the slot vector merely corrects a bias toward certain answer letters, since frozen
Qwen3.5-2B, for instance, tends to pick the second option when uncertain. To test this directly, we fit the strongest
possible letter-bias correction: one scalar offset per answer letter added to the frozen model's letter
log-probabilities. On each fold, we fit these offsets on all non-test items using either gold labels
(Table~\ref{tab:gold}) or the same attention pseudo-labels used to train the slot token (Table~\ref{tab:lfcal}), and
evaluate on the same test items.

Letter bias does not explain the token's gains. With gold labels, the slot token outperforms the gold-fitted letter
correction in all $13$ settings (McNemar $p\le 0.008$); the correction accounts for roughly two-thirds of the
gold-label gain on Qwen3.5-2B CV-Bench, but only $0$--$5$ points almost everywhere else. In the label-free setting, the
token beats the label-free letter correction in $11$ of $13$ settings ($p<0.05$, by $+3.6$ to $+18.8$ points) and ties
in the other two: Qwen3-VL-2B on CV-Bench ($+2.2$ [$+0.0$, $+4.3$], $p=0.065$) and Gemma~4 E4B on CV-Bench (the
negative-gap case). Letter bias accounts for a large share of the label-free gain only on Qwen3.5 CV-Bench (at 2B, the
correction alone gives $+9.8$ of the token's $+14.1$ points) and on CV-Bench Distance, where the token ($78.8\%$) still
beats the best single answer offset fitted with gold labels ($73.0\%$). By contrast, when a Qwen3.5-27B EmbSpatial-2D
token is transferred to SpatialMQA, it gains $+3.7$ points, but per-answer offsets fitted with labels already reach
$84.7\%$ and adding the token yields $84.6\%$, showing that this 27B transfer is purely an answer-bias shift.

\begin{table*}[ht]
\centering
\small
\begin{tabular}{llccccc}
\toprule
Model & Benchmark & Frozen & Calibration & Gold-label token & Token $-$ calibration & LoRA \\
\midrule
Qwen3.5-0.8B & CV-Bench Rel.    & 70.8 & 75.5 & 86.5 & $+10.9$ & -- \\
Qwen3.5-2B   & CV-Bench Rel.    & 77.7 & 88.3 & 94.0 & $+5.7$  & 95.2 \\
Qwen3-VL-2B  & CV-Bench Rel.    & 88.3 & 88.0 & 92.8 & $+4.8$  & 96.6 \\
LLaVA-1.5-7B & CV-Bench Rel.    & 64.8 & 61.8 & 84.0 & $+22.2$ & 86.8 \\
Gemma 4 E4B  & CV-Bench Rel.    & 82.5 & 86.2 & 89.5 & $+3.4$  & -- \\
Qwen3.5-0.8B & EmbSpatial-2D    & 52.6 & 57.7 & 72.7 & $+15.0$ & -- \\
Qwen3.5-2B   & EmbSpatial-2D    & 71.2 & 72.6 & 82.2 & $+9.6$  & 89.9$^*$ \\
Qwen3-VL-2B  & EmbSpatial-2D    & 69.6 & 70.3 & 86.1 & $+15.9$ & -- \\
Gemma 4 E4B  & EmbSpatial-2D    & 67.7 & 67.5 & 79.3 & $+11.8$ & -- \\
Qwen3-VL-8B  & EmbSpatial-2D    & 84.1$^\S$ & 83.8 & 88.6 & $+4.8$  & -- \\
Qwen3.5-9B   & EmbSpatial-2D    & 79.9 & 81.5 & 89.4 & $+7.9$  & -- \\
Qwen3.5-2B   & EmbSpatial depth & 55.2 & 61.0 & 66.3 & $+5.3$  & -- \\
Qwen3-VL-8B  & 3DSRBench        & 58.2 & 57.8 & 60.2 & $+2.5$  & -- \\
\bottomrule
\end{tabular}
\caption{\textbf{Gold-label slot token and baselines} (accuracy in \%, letter likelihood). \emph{Calibration} adds one
offset per answer letter fitted on non-test folds. LoRA uses rank 8 with the same data, loss, and model selection.
$^*$Scored on generated text because letter log-probabilities were not saved; LoRA models output clean single letters,
and where both metrics exist they agree. $^\S$Frozen Qwen3-VL-8B scores $84.0$ in Table~\ref{tab:main}; the gold-token
and label-free evaluations ran separate frozen passes that differed on one item.}
\label{tab:gold}
\end{table*}

\begin{table*}[ht]
\centering
\footnotesize
\setlength{\tabcolsep}{3pt}
\begin{tabular}{lccccccc}
\toprule
 & & & \multicolumn{2}{c}{Letter correction} & Label-free & Token $-$ label-free & \\
\cmidrule(lr){4-5}
Setting & $n$ & Frozen & label-free & gold-fit & token & correction [95\% CI] & $p$ \\
\midrule
Qwen3.5-0.8B CV-Bench & 650 & 70.8 & 76.0 & 75.5 & 80.0 & $+4.0$ [$+0.9$, $+7.1$] & $0.014$ \\
Qwen3.5-2B CV-Bench & 650 & 77.7 & 87.5 & 88.3 & 91.8 & $+4.3$ [$+2.0$, $+6.6$] & $<0.001$ \\
Qwen3-VL-2B CV-Bench & 650 & 88.3 & 88.8 & 88.0 & 90.9 & $+2.2$ [$+0.0$, $+4.3$] & $0.065$ \\
LLaVA-1.5-7B CV-Bench & 650 & 64.8 & 62.8 & 61.8 & 81.5 & $+18.8$ [$+14.8$, $+22.6$] & $<0.001$ \\
Gemma 4 E4B CV-Bench & 650 & 82.5 & 84.5 & 86.2 & 84.5 & $+0.0$ [$-2.9$, $+2.9$] & $1.0$ \\
Qwen3.5-0.8B EmbSpatial-2D & 2434 & 52.6 & 57.7 & 57.7 & 68.0 & $+10.3$ [$+8.4$, $+12.1$] & $<0.001$ \\
Qwen3.5-2B EmbSpatial-2D & 2434 & 71.2 & 73.2 & 72.6 & 81.8 & $+8.5$ [$+6.9$, $+10.2$] & $<0.001$ \\
Qwen3-VL-2B EmbSpatial-2D & 2434 & 69.6 & 70.3 & 70.3 & 85.3 & $+15.0$ [$+13.2$, $+16.8$] & $<0.001$ \\
Qwen3.5-4B EmbSpatial-2D & 2434 & 81.0 & 82.6 & 83.0 & 87.3 & $+4.7$ [$+3.3$, $+6.1$] & $<0.001$ \\
Gemma 4 E4B EmbSpatial-2D & 2434 & 67.7 & 67.9 & 67.5 & 77.3 & $+9.4$ [$+7.6$, $+11.1$] & $<0.001$ \\
Qwen3-VL-8B EmbSpatial-2D & 2434 & 84.0 & 84.3 & 83.9 & 87.9 & $+3.6$ [$+2.5$, $+4.7$] & $<0.001$ \\
Qwen3.5-9B EmbSpatial-2D & 2434 & 79.9 & 81.3 & 81.5 & 88.5 & $+7.1$ [$+5.7$, $+8.6$] & $<0.001$ \\
Qwen3.5-2B CV-Bench Distance & 600 & 64.7 & 71.7 & 70.5 & 78.8 & $+7.2$ [$+3.0$, $+11.2$] & $0.001$ \\
\bottomrule
\end{tabular}
\caption{\textbf{Label-free letter-bias correction vs.\ the label-free slot token} (accuracy in \%, letter likelihood,
5-fold CV). \emph{Label-free correction} adds one offset per answer letter to the frozen letter log-probabilities,
fitted per fold to the attention pseudo-labels on all non-test items and evaluated on the same test items as the token.
\emph{Gold-fit correction} fits the same offsets to gold labels, reproducing the calibration column of
Table~\ref{tab:gold} aside from Qwen3-VL-8B ($83.9$ vs.\ $83.8$), where two frozen passes differed on one item.
$p$-values are McNemar tests comparing the label-free token against the label-free correction.}
\label{tab:lfcal}
\end{table*}

\section{The gap as a quick check}
\label{app:gap}
Measuring the gap requires gold labels on a small diagnostic set, since both the oracle accuracy and the frozen
accuracy are scored against ground truth; around $100$ labelled items are enough to tell whether the gap is clearly
positive. As a practical rule of thumb, if the gap is zero or negative, a label-free token should not be expected to
help.

\begin{figure}[ht]
  \centering
  \includegraphics[width=0.9\linewidth]{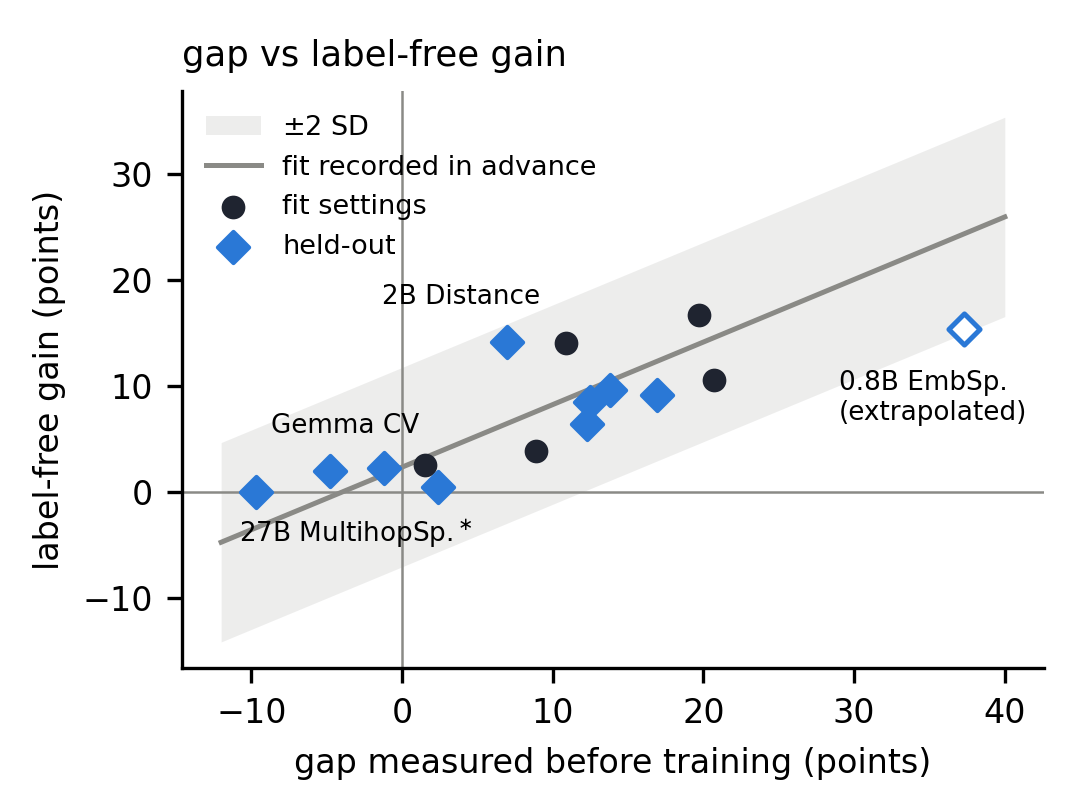}
  \caption{\textbf{Gap vs.\ label-free gain.} Grey line and band: linear fit on five early settings ($\pm 2$\,SD); its
  8B point used an earlier label-chosen layer (gap $+8.9$). Blue diamonds: later settings from Table~\ref{tab:gap}
  ($^\ast$one or two folds; open diamond lies outside the fitted gap range).}
  \label{fig:gap}
\end{figure}

To check how well the gap tracks eventual gains, we fitted a simple line, $\text{gain} = 2.35 + 0.59\,\text{gap}$
(residual SD $4.7$), on our first five settings and recorded predictions for subsequent settings before running them.
Figure~\ref{fig:gap} and Table~\ref{tab:gap} compare those predictions with the observed outcomes. Every observed gain
falls inside its $\pm 2$\,SD band, and no setting with a zero or negative gap produced a reliable gain. This is only a
rough diagnostic: the line rests on five points, its intervals span roughly $\pm 9$ points, and the widest gap
($+37.3$) sits well outside the fitted range. Even so, across all 16 trained settings, the gap accounts for more of the
variance in gain than raw headroom ($100 - \text{frozen accuracy}$) alone ($R^2$ of $0.66$ vs.\ $0.48$, with partial
$r=0.67$ controlling for headroom). High-headroom tasks with negative gaps gain nothing (for example, Qwen3.5-27B on
MultihopSpatial has $30$ points of headroom but gains $0.0$).

\begin{table}[ht]
\centering
\scriptsize
\setlength{\tabcolsep}{1.5pt}
\begin{tabular}{lcccc}
\toprule
Setting & Gap & Predicted [$\pm2$SD] & Before & Gain \\
\midrule
Qwen3.5-4B EmbSp.             & $+12.3$ & $+9.5$ [$+0.2$, $+18.9$]   & yes & $+6.4$ \\
Qwen3.5-0.8B CV-Bench         & $+16.9$ & $+12.3$ [$+2.9$, $+21.6$]  & yes & $+9.2$ \\
Gemma 4 E4B EmbSp.            & $+13.8$ & $+10.5$ [$+1.1$, $+19.8$]  & yes & $+9.6$ \\
Gemma 4 E4B CV-Bench          & $-4.8$  & $-0.5$ [$-9.9$, $+8.9$]    & yes & $+2.0$ \\
Qwen3.5-0.8B EmbSp.$^\dagger$ & $+37.3$ & $+24.2$ [$+14.8$, $+33.5$] & yes & $+15.4$ \\
Qwen3.5-27B EmbSp.$^\ast$     & $+2.4$  & $+3.8$ [$-5.6$, $+13.2$]   & yes & $+0.5$ \\
Qwen3.5-9B EmbSp.             & $+12.5$ & $+9.7$ [$+0.3$, $+19.1$]   & no  & $+8.5$ \\
Qwen3.5-2B Distance           & $+7.0$  & $+6.5$ [$-2.9$, $+15.9$]   & no  & $+14.2$ \\
Qwen3.5-27B rotated$^\ast$    & $-1.2$  & $+1.7$ [$-7.7$, $+11.0$]   & no  & $+2.3$ \\
Qwen3.5-27B MultihopSp.$^\ast$ & $-9.7$ & no reliable gain           & no  & $+0.0$ \\
\bottomrule
\end{tabular}
\caption{\textbf{Measured gap, predicted gain, and observed outcome} for settings trained after the five-point linear
fit (label-free gain in points). \emph{Before} indicates whether the prediction was recorded before the runs.
$^\ast$One or two folds; $^\dagger$outside the fitted gap range.}
\label{tab:gap}
\end{table}

\FloatBarrier
\section{Implementation}
\label{app:impl}

Both the attention post-processing (subtracting the mean attention of later text tokens, thresholding at the $0.75$
quantile, and taking the centroid) and the training settings (injection and attention depth at $0.44$ of the decoder,
e.g., layer 14 of LLaVA-1.5's 32 layers; learning rate $3\times 10^{-4}$; weight decay $10^{-4}$; four epochs; norm cap
at $\lVert h\rVert$) were carried over directly from our prior work~\cite{relhome} and held fixed without tuning across
every label-free run, model, and benchmark. During training, the cached-prefix forward pass (encoding the image and
question once and backpropagating only through the answer slot) agrees with a full forward pass within $<0.3$ maximum
logit difference.

\FloatBarrier
\section{Attention sinks and the teacher}
\label{app:sinks}
Every VLM we examined contains image tokens that draw unusually high attention from all text tokens, typically at fixed
positions. On Qwen3.5 and Gemma~4, just $2$--$5\%$ of image tokens absorb $17$--$33\%$ of object-word attention, whereas
on Qwen3-VL fewer than $3\%$ of attention goes to such tokens. To check whether these sinks distort our teacher, we
compared teacher accuracy using raw centroids, our standard post-processed centroids, and centroids computed after
zeroing outlier sink tokens.

On Qwen models, raw centroids already fall within about one point of our post-processed centroids (on CV-Bench:
Qwen3.5-0.8B $87.7$ vs.\ $87.7\%$, Qwen3.5-2B $88.5$ vs.\ $88.6\%$, Qwen3-VL-2B $88.8$ vs.\ $89.8\%$). Explicitly
zeroing sink tokens actually lowers teacher accuracy on Qwen3.5 (by $-3.7$ and $-2.3$ on CV-Bench, and by $-0.7$ to
$-1.9$ on EmbSpatial-2D across 0.8B--27B) and on Qwen3-VL-2B CV-Bench ($-2.2$), leaves Qwen3-VL on EmbSpatial-2D
unchanged ($\pm 0.1$), and helps only Gemma~4 E4B, whose sinks are the most extreme ($+2.3$ [$+0.2$, $+4.5$] on
CV-Bench and $+3.1$ [$+2.0$, $+4.1$] on EmbSpatial-2D). Inspection shows why: the outlier threshold also removes
$21$--$34\%$ of true object-peak tokens in Qwen3.5 and Gemma.

\FloatBarrier
\section{3DSRBench breakdown and placement ablations}
\label{app:further}

\paragraph{3DSRBench by subtype.}\label{app:3dsr}
Breaking down the five-fold Qwen3.5-2B transfer results on 3DSRBench (reported as frozen / label-free token /
gold-label LoRA / label-free LoRA) clarifies why the overall score is near zero. On the $875$ location subtypes, the
accuracies are $63.1$ / $66.8$ / $62.5$ / $61.6\%$, giving the token a $+3.7$ [$-0.3$, $+7.7$] gain over frozen. On the
$525$ height and next-to items, which are designed so that 2D cues mislead, all adapted models drop: $54.7$ / $48.6$ /
$49.3$ / $49.3\%$ (token minus frozen: $-6.1$ [$-11.9$, $-0.3$]). On the $1{,}225$ orientation items, all methods sit
near the frozen baseline ($44.9$ / $46.0$ / $46.4$ / $45.8\%$).

\paragraph{Prompt perturbations and token placement.}
On Qwen3.5-2B CV-Bench (gold labels), rewording the instruction or changing the option formatting does not affect
accuracy. Adding the vector directly to the final prompt token instead of duplicating an answer slot costs $1.7$ points
($92.3$ vs.\ $94.0\%$). Reversing the option order costs the answer-slot token about $5$ points, whereas a token placed
at the start of the prompt loses only about $1$ point. Using one or eight start-of-prompt soft tokens reaches $93.1\%$
and $95.1\%$, respectively.

\end{document}